\pdfoutput=1
\documentclass[11pt,letterpaper]{article}
\usepackage[T1]{fontenc}
\usepackage{lmodern,amsmath,amssymb,amsthm,microtype,booktabs}
\usepackage[margin=1in]{geometry}
\usepackage{xcolor,fancyhdr}
\definecolor{ink}{RGB}{27,56,85}
\usepackage[colorlinks,allcolors=ink]{hyperref}
\newcommand{\repourl}{https://github.com/ArthurWalraven/quadratic-no-clash-teaching}
\newcommand{\repocommit}{390bdb0f2e65104ff21b48f1a8429ed73cb2dcec}
\newtheorem{mainthm}{Theorem}
\newtheorem{proposition}[mainthm]{Proposition}
\newtheorem{corollary}[mainthm]{Corollary}
\theoremstyle{definition}
\newtheorem{remark}[mainthm]{Remark}
\newtheorem{definition}{Definition}
\newcommand{\VC}{\operatorname{VCdim}}
\newcommand{\TD}{\operatorname{TD}}
\newcommand{\RTD}{\operatorname{RTD}}
\newcommand{\NC}{\operatorname{NCTD}}
\newcommand{\SSC}{\operatorname{SSC}}
\newcommand{\cC}{\mathcal C}
\newcommand{\dom}{\operatorname{dom}}
\newcommand{\code}[1]{\texttt{\small #1}}
\title{Quadratic lower bounds for recursive teaching,\\no-clash teaching and stable sample compression\thanks{Preliminary announcement.}}
\author{%
  Fabricio~Benevides\textsuperscript{1}\quad
  Arthur~da~Cunha\textsuperscript{2}\quad
  Allen~Ibiapina\textsuperscript{1}\quad
  Rafael~Fernandes~Moura\textsuperscript{1}\\[.4em]
  \small\textsuperscript{1}\,Departamento de Matemática, Universidade Federal do Ceará, Fortaleza, Brazil%
  \thanks{Supported by CNPq (313558/2025-6) and FAPESB (EDITAL No 012/2022 - UNIVERSAL - NºAPP0044/2023).}\\
  \textsuperscript{2}\,Sumary Research, Copenhagen, Denmark}
\date{}
\makeatletter
\renewcommand{\@maketitle}{%
  \newpage\null
  \begin{center}
    {\LARGE \@title\par}
    \bigskip
    {\large \@author\par}
  \end{center}}
\makeatother
\begin{document}
\maketitle
\begin{abstract}
For every sufficiently large integer $d$ we construct a finite binary
concept class of VC dimension $d$ in which every concept has the same
teaching dimension $r$, where $c\,d^2\le r\le C\,d^2$ for absolute
constants $c,C>0$, and whose recursive and no-clash teaching dimensions
are also equal to $r$. This gives a negative answer to the question of
Simon and Zilles on the linearity of recursive teaching dimension in
the VC dimension, and to the question of Kirkpatrick, Simon and Zilles
whether the no-clash teaching dimension is bounded by the VC dimension.
Together with the quadratic upper bound of Hu, Wu, Li and Wang, it
determines the largest possible minimum, recursive and no-clash
teaching dimensions at VC dimension $d$ up to a constant factor.
Every stable labeled sample compression scheme for the class has size
at least $r$, even with improper reconstruction and side information,
while the smallest unlabeled sample compression scheme for the class
has size exactly $d$. This preliminary version states the results
without proofs. The main theorem and its quantitative refinement
have been formalized and checked in Lean~4, and the formal proofs are
publicly available. A human-readable exposition of the proofs is in
preparation.
\end{abstract}

\section{Introduction}

Let $\cC$ be a finite binary concept class of VC dimension $d$.
Its minimum teaching dimension $t(\cC)$ is the smallest cardinality
of a labeled sample consistent with exactly one member of $\cC$.
The recursive teaching dimension $\RTD(\cC)$~\cite{doliwa} is the
maximum of $t(\mathcal B)$ over nonempty subclasses $\mathcal B\subseteq\cC$.
Since VC dimension is monotone under inclusion, the question of
Simon and Zilles~\cite{simon} whether $\RTD(\cC)=O(d)$ is equivalent
to asking whether $t(\cC)=O(d)$. Hu, Wu, Li and Wang~\cite[Theorem~6]{hu}
proved the upper bound $\RTD(\cC)=O(d^2)$. The largest ratio
$\RTD(\cC)/d$ previously known was $5/3$~\cite{cct}.

We consider also the no-clash teaching model of Kirkpatrick, Simon
and Zilles~\cite{nc}. Each concept $f$ is assigned a sample $T(f)$
labeled by $f$. For distinct $f,g$, at least one of $T(f)$ and
$T(g)$ must distinguish $f$ from $g$. The minimum possible value of
$\max_f |T(f)|$ is the no-clash teaching dimension $\NC(\cC)$.
Every recursive teaching plan induces a no-clash map. Kirkpatrick,
Simon and Zilles asked whether $\NC(\cC)\le d$ holds in general, and
no class with $\NC(\cC)>d$ was known~\cite{nc,fallat}. We also
consider stable sample compression, a notion introduced by Bousquet,
Hanneke, Moran and Zhivotovskiy~\cite{bhmz}, in the prediction-based
formulation of Hanneke and Kontorovich~\cite{stable}.

Theorem~\ref{thm:main} below answers both questions in the negative.
With the upper bound of Hu, Wu, Li and Wang, it shows that the largest
possible values of $t$, $\RTD$ and $\NC$ at VC dimension $d$ are of
order $d^2$ (Corollary~\ref{cor:order}). It also gives the same lower
bound for stable sample compression, while the smallest unlabeled
sample compression scheme for the same class has size $d$.
The purpose of this note is to state the results precisely, in the
form in which they have been formalized, and to point to the
machine-checked proofs. The note contains no proofs. A human-readable
exposition of the proofs will be provided as a replacement of this note.

\section{Definitions}\label{sec:def}
\subsection{Concept classes and samples}
Throughout, $X$ is a finite domain and
$\varnothing\ne\cC\subseteq\{0,1\}^X$. We identify a concept $f$
with its row in the binary matrix representing $\cC$. For $U\subseteq X$, write
$\cC|_U=\{f|_U:f\in\cC\}$ for the trace of $\cC$ on $U$.
The class \emph{shatters} $U$ if $\cC|_U=\{0,1\}^U$, and
\[
 \VC(\cC)=\max\{|U|:U\subseteq X,\ \cC|_U=\{0,1\}^U\}.
\]

A labeled example is a pair $(x,b)\in X\times\{0,1\}$. It is
\emph{positive} if $b=1$.
We regard samples as sets of labeled examples and put
\[
 S_f=\{(x,f(x)):x\in X\},\qquad
 \mathcal S(\cC)=\bigcup_{f\in\cC}2^{S_f}.
\]
Thus $S_f$ is the complete sample of $f$ and $\mathcal S(\cC)$ is
the family of realizable samples. A function $g:X\to\{0,1\}$ is
\emph{consistent} with $S$ if $g(x)=b$ for every $(x,b)\in S$,
equivalently if $S\subseteq S_g$. We write $\dom S$ for the
projection of $S$ onto $X$.

\subsection{Teaching dimensions}
A \emph{teaching set} for $f$ in $\cC$ is a sample $S\subseteq S_f$
with which $f$ is the unique consistent member of $\cC$. Its minimum
cardinality is the teaching dimension of $f$ in $\cC$, namely
\[
 \TD(f,\cC)=\min\{|U|: U\subseteq X,\
     f|_U\ne g|_U\ \text{for all }g\in\cC\setminus\{f\}\}.
\]
The minimum, worst-case and recursive teaching
dimensions are defined, respectively, by
\begin{equation*}
 \begin{aligned}
 t(\cC)&=\min_{f\in\cC}\TD(f,\cC),&
 \TD(\cC)&=\max_{f\in\cC}\TD(f,\cC),\\
 \RTD(\cC)&=\max_{\varnothing\ne B\subseteq\cC}t(B).
 \end{aligned}
\end{equation*}
In particular, all three parameters vanish on a singleton.

\begin{definition}[No-clash teaching~\cite{nc}]\label{def:nc}
A \emph{teaching map} on $\cC$ is a function
\[
 T:\cC\longrightarrow 2^{X\times\{0,1\}}
 \quad\text{such that}\quad T(f)\subseteq S_f\quad(f\in\cC).
\]
Its order is $\max_{f\in\cC}|T(f)|$. Two distinct concepts $f,g$
\emph{clash} under $T$ if $g$ is consistent with $T(f)$ and $f$ is
consistent with $T(g)$. The map is \emph{no-clash} if no such pair
exists. The \emph{no-clash teaching dimension} of $\cC$ is
\[
 \NC(\cC)=\min_{T\ \text{no-clash}}\ \max_{f\in\cC}|T(f)|.
\]
\end{definition}

In particular, $T(f)$ need not be a teaching set for $f$.

\subsection{Stable sample compression}
A deterministic labeled sample compression scheme for $\cC$ is
a pair of maps
\[
 \kappa:\mathcal S(\cC)\to\mathcal S(\cC),\qquad
 \rho:\mathcal S(\cC)\to\{0,1\}^X
\]
such that, for every $S\in\mathcal S(\cC)$, the compressed sample
$K_S=\kappa(S)$ is contained in $S$ and the reconstructed hypothesis
$h_S=\rho(K_S)$ is consistent with $S$. The reconstruction receives
only the compressed sample, with no side information. The size of the
scheme is $\max_{S\in\mathcal S(\cC)}|K_S|$. Reconstruction is \emph{proper}
if $h_S\in\cC$ for every $S$. We allow improper reconstruction.

Following the prediction-based formulation of stability~\cite{stable},
we call a scheme \emph{stable} if
\begin{equation*}
 K_S\subseteq R\subseteq S\quad\Longrightarrow\quad h_R=h_S
 \qquad(S\in\mathcal S(\cC)).
\end{equation*}
Equality here is on all of $X$. Write $\SSC(\cC)$ for the minimum
size of a stable scheme.

An \emph{unlabeled} sample compression scheme of size $k$ for $\cC$ is
a pair of maps $\kappa,\rho$, where $\kappa$ assigns to every realizable
sample $S$ a set $\kappa(S)\subseteq\dom S$ of at most $k$ points and
$\rho$ assigns to every such set a function $X\to\{0,1\}$, such that
$\rho(\kappa(S))$ is consistent with $S$ for every realizable $S$.

\section{Results}\label{sec:results}

\begin{mainthm}[Main theorem]\label{thm:main}
There exist absolute constants $c,C>0$ and an integer $d_0$ such that
for every integer $d\ge d_0$ there are a finite set $X$, a class
$\cC\subseteq\{0,1\}^X$ and an integer $r$ with
$c\,d^2\le r\le C\,d^2$ and the following properties.
\begin{enumerate}
\item[(i)] $\VC(\cC)=d$.
\item[(ii)] $\TD(f,\cC)=r$ for every $f\in\cC$, and every $f\in\cC$
  has a teaching set of $r$ positive examples. Consequently
  $t(\cC)=\RTD(\cC)=\TD(\cC)=r$.
\item[(iii)] $\NC(\cC)=r$.
\item[(iv)] $\SSC(\cC)\ge r$: every stable labeled sample
  compression scheme for $\cC$, including one with improper
  reconstruction, has size at least $r$. More generally, let $A$ be
  any map from realizable samples to functions $X\to\{0,1\}$, and
  suppose every $f\in\cC$ has a set $K_f\subseteq S_f$ such that
  $A(R)=f$ whenever $K_f\subseteq R\subseteq S_f$. Then
  $\max_f|K_f|\ge r$.
\item[(v)] $\cC$ has an unlabeled sample compression scheme of size
  $d$ and none of smaller size.
\item[(vi)] For every $U\subseteq X$ and every $g\in\cC|_U$, the
  number of $f\in\cC$ with $f|_U=g$ is at least $2^{r-|U|}$. In
  particular, every labeling in a trace on $d+1$ coordinates has at
  least $2^{r-d-1}$ extensions, although by (i) each such trace omits
  a labeling.
\end{enumerate}
\end{mainthm}

Since $A$ may depend on all of $R$, the second part of (iv) covers
schemes in which the reconstruction receives, besides the compressed
sample, an arbitrary message computed from the sample.

\begin{proposition}\label{prop:ssc}
For every finite binary class $\cC$,
\[
 \NC(\cC)\le\SSC(\cC)\qquad\text{and}\qquad
 \NC(\cC)\le\RTD(\cC)\le\TD(\cC).
\]
\end{proposition}

Thus the bound $\SSC(\cC)\ge r$ in (iv) follows from (iii). Neither
inequality is new. The
inequality $\NC(\cC)\le\SSC(\cC)$ is Theorem~30 of the preprint of
Mansouri and Zilles~\cite{mz}, which derives from it the lower bound
$\lceil d/2\rceil$ for stable schemes. That preprint was later
withdrawn. The inequality $\NC(\cC)\le\SSC(\cC)$ is part of the
formalization; for the second chain of inequalities, which is not,
see~\cite{nc}.

\begin{corollary}\label{cor:order}
For an integer $d\ge0$, let $t^*(d)$, $\RTD^*(d)$ and $\NC^*(d)$ be the
largest values of $t(\cC)$, $\RTD(\cC)$ and $\NC(\cC)$ over finite
classes $\cC$ of VC dimension $d$. These values are finite. Each of
them is at most $C'd^2$ for every $d$, for an absolute constant $C'$,
and at least $c\,d^2$ for $d\ge d_0$, with $c$ and $d_0$ as in
Theorem~\ref{thm:main}.
\end{corollary}

The upper bound is Theorem~6 of Hu, Wu, Li and Wang~\cite{hu} combined
with $t(\cC)\le\RTD(\cC)$ and Proposition~\ref{prop:ssc}, and is not
part of the formalization.

\begin{remark}\label{rem:fraction}
Theorem~\ref{thm:main} remains true with the following addition, where
$k=r-1$. For every no-clash
teaching map $T$ on $\cC$, at most a fraction $(k^{11}+1)/2^{k^2}$ of
the concepts $f\in\cC$ satisfy $|T(f)|<r$. The same holds for $|K_f|$
in place of $|T(f)|$, for every family $(K_f)$ as in (iv).
\end{remark}

\section{Formal verification}\label{sec:lean}

Theorem~\ref{thm:main}, the inequality $\NC(\cC)\le\SSC(\cC)$ of
Proposition~\ref{prop:ssc} and Remark~\ref{rem:fraction} are formalized in Lean~4 (toolchain
\code{leanprover/\allowbreak{}lean4:\allowbreak{}v4.\allowbreak{}33.\allowbreak{}0}) with Mathlib (v4.33.0, commit \code{db584cd}). The repository
is \expandafter\url\expandafter{\repourl}, commit \texttt{\repocommit}. The main theorem is the declaration
\code{Quadratic.\allowbreak{}main} in \code{Quadratic.\allowbreak{}lean}. The file \code{Checks/\allowbreak{}Quadratic.\allowbreak{}lean}
restates Theorem~\ref{thm:main} (\code{QuadraticVerification.\allowbreak{}simultaneous})
using only finite sets and explicit encoders and decoders, independent
of the project's definitions.

\begin{center}
\small
\begin{tabular}{@{}p{0.27\textwidth}p{0.68\textwidth}@{}}
\toprule
Statement & Lean declaration\\
\midrule
Theorem~\ref{thm:main} & \code{Quadratic.\allowbreak{}main}; items are fields of \code{Quadratic.\allowbreak{}Bounds}:\\
\quad(i)--(iii) & \code{vc}; \code{positive}, \code{minimum}, \code{recursive}, \code{maximum}; \code{noclash}\\
\quad(iv) & \code{stableSize}, \code{stable}; side information: the theorem\newline\code{Quadratic.\allowbreak{}Bounds.\allowbreak{}stable\_\allowbreak{}auxiliary}\\
\quad(v), (vi) & \code{unlabeled}, \code{unlabeledLower}; \code{many}, \code{missing}\\
Remark~\ref{rem:fraction} & \code{Quadratic.\allowbreak{}fraction}\\
$\NC(\cC)\le\SSC(\cC)$ & \code{GraphTeaching.\allowbreak{}Samples.\allowbreak{}nctd\_\allowbreak{}le\_\allowbreak{}ssc}\\
$\TD(f,\cC)$, $t$, $\TD(\cC)$, $\RTD$
  & \code{NQT.\allowbreak{}teachingDim}, \code{GraphTeaching.\allowbreak{}t},\newline\code{GraphTeaching.\allowbreak{}td}, \code{GraphTeaching.\allowbreak{}rtd}\\
$\NC$, $\SSC$ & \code{MutualTests.\allowbreak{}nctd}, \code{GraphTeaching.\allowbreak{}Samples.\allowbreak{}ssc}\\
Unlabeled compression & \code{UnlabeledCompression.\allowbreak{}HasUnlabeledCompression}\\
$\VC$ & Mathlib's \code{Finset.\allowbreak{}vcDim}\\
\bottomrule
\end{tabular}
\end{center}

Concept classes are represented as \code{Finset (Finset (Fin n))}, each
concept being identified with the set of points labeled one.

\section*{Declaration of AI assistance}
GPT Astra 6.2 and 6.3 were used to obtain and refine the arguments, to
locate references, and to produce the Lean formalization.
Claude helped to compose this announcement, but the authors take full responsibility for its content.

\end{document}